\documentclass{article}
\usepackage[preprint]{neurips_2024}

\author{
Nanbeige Lab, Boss Zhipin
}

\usepackage{booktabs}
\usepackage{makecell}  

\usepackage[utf8]{inputenc} 
\usepackage[T1]{fontenc}    
\usepackage{hyperref}       
\usepackage{url}            
\usepackage{amsfonts}       
\usepackage{nicefrac}       
\usepackage{microtype}      
\usepackage[table]{xcolor}  
\usepackage{minted}
\usepackage{tikz}
\usepackage{nicematrix}
\usepackage{listings}

\usepackage{tcolorbox}
\tcbuselibrary{listings, skins}
\tcbuselibrary{breakable}
\usepackage{algorithm}
\usepackage{algpseudocode}
\usepackage{amsmath}
\usepackage{graphicx}
\usetikzlibrary{arrows.meta,positioning,fit}
\usepackage{amsthm}
\usepackage{color}
\usepackage{xspace}
\usepackage[misc]{ifsym}

\usepackage[ruled, vlined, nofillcomment, linesnumbered, algo2e]{algorithm2e}

\usepackage{multirow}
\usepackage{balance}
\usepackage{enumitem}
\usepackage{stfloats}
\usepackage{diagbox}
\usepackage{fancyhdr}
\definecolor{result_color}{RGB}{250,250,210}
\usepackage{bm}

\newcommand{\ignore}[1]{}
\newcommand{\paratitle}[1]
{\vspace{1.5ex}\noindent\textbf{#1}}

\title{\large{Nanbeige4.3-3B: Effective On-Policy Distillation for Strong Compact Agents}}

\begin{document}
\noindent\includegraphics[height=0.8cm]{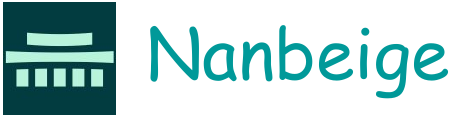}

\maketitle

\begin{abstract}
We present \textbf{Nanbeige4.3-3B}, a compact model built on a Looped Transformer architecture with only 3B non-embedding parameters that delivers strong agentic and reasoning capabilities. Building on Nanbeige4.2-3B, we use Nanbeige4.3-33B as the teacher to strengthen the compact model's ability to handle long-horizon interactions. To bridge the teacher--student capability gap, we introduce \textbf{On-Policy Distillation (OPD)} between supervised fine-tuning (SFT) and reinforcement learning (RL). The objective combines dense token-level supervision on student-generated turns with response-level reward weighting, concentrating distillation on responses where the student has more to learn from the teacher. Our data curation pipeline preserves task diversity while upsampling critical decisions, challenging turns, and student errors, and filtering out turns with unreliable teacher supervision or limited room for improvement. Experiments show that our OPD method delivers substantial standalone gains and supports further improvements through subsequent RL. Across 41 benchmarks spanning coding, tool use, professional office work, deep search, and complex reasoning, Nanbeige4.3-3B outperforms all $\le$4B baselines by a wide margin and takes the overall lead over larger 9B and 15B models. Its agentic performance is robust across diverse harnesses, leading the compared models in all nine tested benchmark--harness combinations. Even in fast, non-thinking mode, it outperforms similarly sized models with thinking enabled on the evaluated agentic tasks. These results demonstrate strong agentic capabilities at a compact parameter scale, supporting both reasoning-intensive and fast interactive workflows. Model weights are available at \url{https://huggingface.co/Nanbeige/Nanbeige4.3-3B}.
\end{abstract}

\begin{figure}[H]
 	\centering
 	\includegraphics[width=1.0\textwidth]{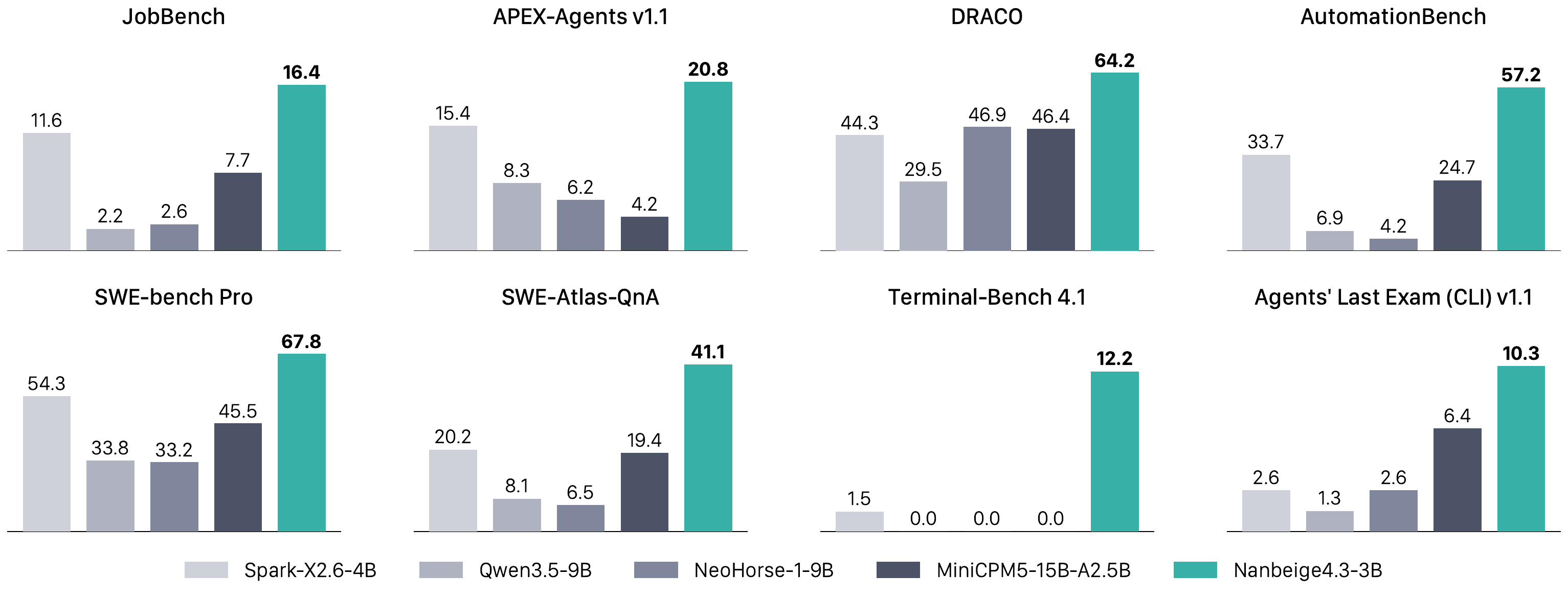}
	\caption{\textcolor{black}{Performance comparison between Nanbeige4.3-3B and other open-sourced models.
  }}
	\label{fig:thinking_performance}
 \end{figure}

\section{Introduction}



Small language models have advanced rapidly in both capability depth and task breadth, achieving markedly stronger reasoning while tackling an increasingly diverse spectrum of multi-step agentic workloads~\cite{neohorse2026,agarwal2026lfm3,spark2026x26}. 
Across software engineering, office workflows, and deep research, they emerge as foundations for responsive on-device assistance. Equipping compact models with reliable multi-turn execution while preserving core reasoning has become a central post-training goal.


A prevailing paradigm for training such compact models begins from a shared backbone refined through pre-training, mid-training, and supervised fine-tuning (SFT), develops specialized domain experts at the same parameter scale, and then consolidates their competencies into a unified model via on-policy distillation (OPD)~\cite{coreteam2026mimov2flashtechnicalreport}.
Although effective for merging multi-domain skills into a single checkpoint, relying on same-scale experts leaves the teachers' own capabilities constrained by their small parameter scale, capping the quality of supervision and limiting how far a compact student can advance on complex, long-horizon agentic tasks.


In this work, we investigate whether replacing same-scale domain experts with a substantially larger teacher from the same model family can unlock greater gains from OPD, and how joint advances in the distillation objective and data curation can further strengthen cross-scale capability transfer. To examine these questions, we build Nanbeige4.3-3B upon Nanbeige4.2-3B, a Looped Transformer model that already exhibits solid agentic competence, using the much larger \href{https://huggingface.co/Nanbeige/Nanbeige4.3-33B}{Nanbeige4.3-33B} as its OPD teacher.
In our training pipeline, OPD bridges strengthened mid-training and SFT with multi-stage reinforcement learning (RL), making cross-scale distillation central to downstream gains.

To effectively improve the student's capability, we introduce a reward-weighted OPD objective that couples fine-grained distribution alignment with response-level quality signals. Specifically, token-level reverse KL supervision provides dense guidance on student-generated rollouts, while response-level reward weighting amplifies distillation where the teacher exhibits a clear advantage, encouraging targeted capability transfer rather than indiscriminate imitation. 
Guided by the same principle, our OPD data curation preserves task diversity across thinking and non-thinking contexts, upsamples critical, challenging, and error-prone turns, and filters out turns where the teacher scores poorly or the student already scores highly, focusing supervision on genuine capability gaps.

Empirically, our OPD stage delivers substantial gains that compound cleanly with subsequent RL, with ablations validating data curation and reward weighting. Across 41 benchmarks spanning coding, tool use, office work, deep research, and reasoning, Nanbeige4.3-3B outperforms all $\leq$4B baselines and leads larger 9B and 15B models overall, completing several challenging tasks where most stall near zero. Moreover, it generalizes reliably across diverse harnesses and, in fast non-thinking mode, surpasses thinking-enabled $\leq$4B peers on average across local professional work and deep research.

Nanbeige4.3-3B pushes the frontier of 3B-scale open-weight models, combining broad, cross-runtime capability across coding, tool use, professional work, and deep research with strong reasoning and fast non-thinking execution. We open-source Nanbeige4.3-3B to advance research on compact generalist agents and encourage further exploration of cross-scale distillation under strict parameter budgets.

\section{Training Pipeline and the Role of OPD}
\label{sec:training}

Starting from Nanbeige4.2-3B-Base, we train Nanbeige4.3-3B through a four-stage pipeline: \emph{Mid-Training} $\rightarrow$ \emph{Supervised Fine-Tuning (SFT)} $\rightarrow$ \emph{On-Policy Distillation (OPD)} $\rightarrow$ \emph{Multi-Stage Reinforcement Learning (RL)}. 
Specifically, mid-training employs a revised data mixture with more agentic trajectories and synthesized knowledge documents, SFT scales task diversity, difficulty, execution environments, and task assets, and RL further refines end-to-end agentic performance.
We also release our training framework along with this project~\footnote{\url{https://github.com/Nanbeige/venus}}.

Compared with Nanbeige4.2-3B, the principal addition to this pipeline is the intermediate \textbf{OPD} stage, positioned directly between SFT and RL with Nanbeige4.3-33B as the teacher. Placing cross-scale OPD at this juncture bridges offline supervised learning and online RL exploration: it leverages dense token-level guidance from the 33B teacher to elevate the student's capability, establishing a substantially stronger initialization for subsequent RL. In \autoref{sec:opd}, we focus on this newly introduced OPD stage, detailing its data construction pipeline and reward-weighted objective.


\section{On-Policy Distillation}
\label{sec:opd}

\begin{figure}[t]
    \centering
    \includegraphics[width=0.95\linewidth]{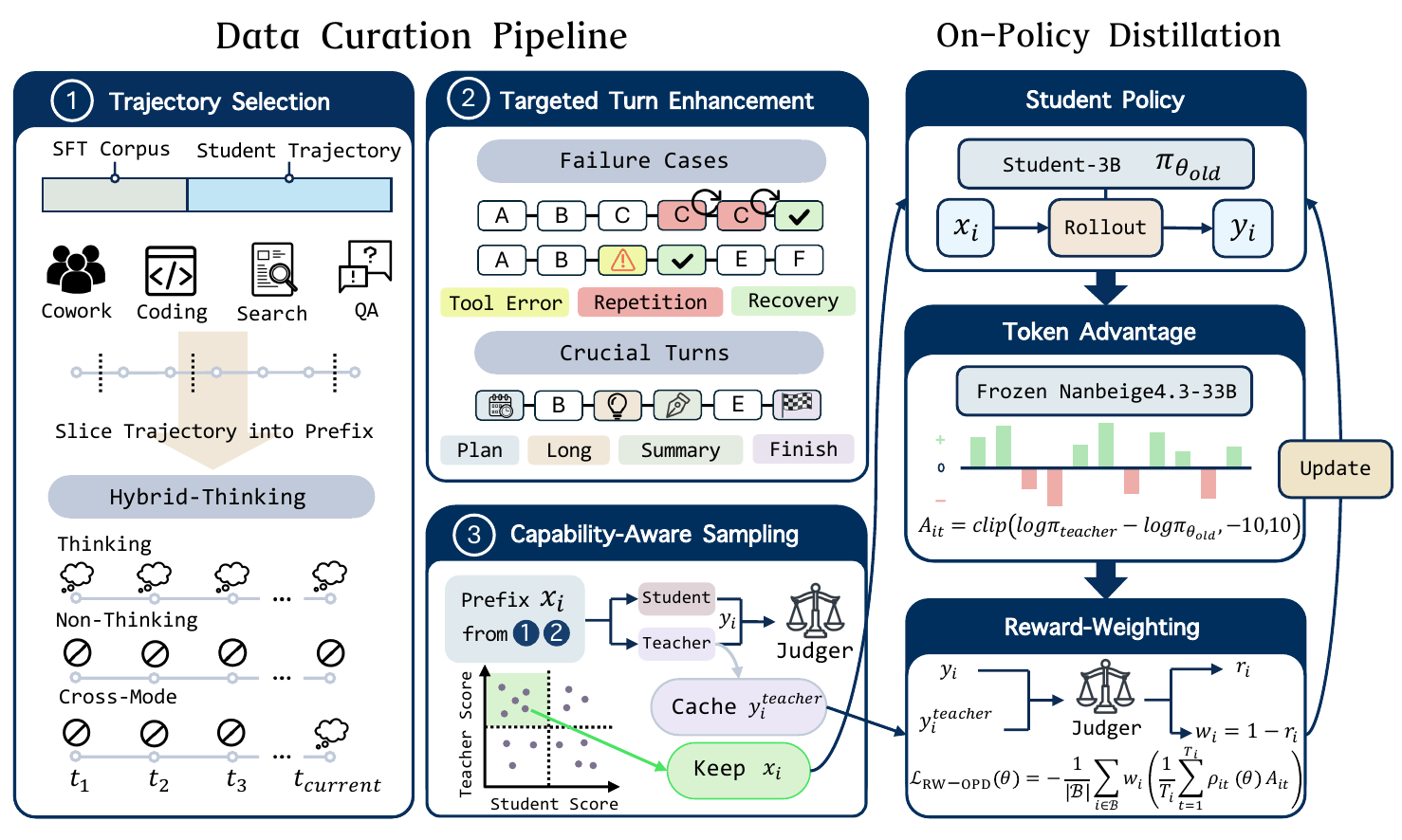}
    \caption{Overview of our On-Policy Distillation framework. 
    }
    \label{fig:opd_overview}
\end{figure}

After SFT, we train the 3B student to generate the next assistant reply from recorded multi-turn histories using Nanbeige4.3-33B as a frozen teacher. As illustrated in \autoref{fig:opd_overview}, our framework consists of two stages. First, the \textbf{Data Curation Pipeline} (\autoref{sec:opd_data}) performs trajectory selection, slices each trajectory into prefixes $x_i$ with hybrid-thinking mixing, applies targeted turn enhancement on failure cases and crucial turns, and runs capability-aware sampling to keep high-value prefixes while caching the teacher's reference replies $y_i^{\mathrm{teacher}}$. Second, \textbf{Reward-Weighted On-Policy Distillation} (\autoref{sec:rw_opd}) rolls out one fresh student reply $y_i$ per prefix, computes clipped token-level advantages $A_{it}$ from the frozen 33B teacher, and applies batch-normalized reward weighting by scoring $y_i$ against $y_i^{\mathrm{teacher}}$ with a judge model.

\subsection{Data Construction}
\label{sec:opd_data}

In our setup, each OPD rollout starts from a recorded interaction history rather than a multi-turn environment, and the current sampling policy generates one fresh assistant reply for the update. Strong generalization to multi-turn tasks therefore hinges on curating diverse histories that cover challenging states where the teacher clearly outperforms the student. We build the training set through three sequential stages: trajectory selection with turn slicing and hybrid-thinking mixing, targeted turn enhancement, and capability-aware sampling.

\subsubsection{Trajectory Selection, Turn Slicing, and Hybrid-Thinking Mixing}

We draw interaction histories from two complementary sources. First, we sample trajectories from the SFT training corpus in proportion to its domain mixture, spanning short \textbf{QA} (Question Answering) tasks, and long-horizon tasks in \textbf{Cowork} (office collaboration), \textbf{DeepSearch} (multi-hop retrieval and research), and \textbf{Code} (software engineering and terminal execution). Second, we collect multi-turn rollouts generated by multiple checkpoints of the 3B student model to capture realistic intermediate states encountered across progressive training stages.

A single recorded trajectory can yield multiple training examples. For any chosen assistant turn, we split the trajectory immediately before that reply and retain all preceding messages---the system prompt, user messages, earlier assistant actions, and tool outputs---while discarding the original reply at that position. We refer to this retained history as a \emph{prefix} $x_i$. 
During OPD, the student generates a fresh reply $y_i$ conditioned on $x_i$.

To support both reasoning and fast-response deployment while improving robustness to varied context formats, we apply \textbf{Hybrid-Thinking Mixing} controlled via \texttt{enable\_thinking} in the chat template:
\begin{itemize}[leftmargin=*,nosep]
    \item \textbf{Thinking.} We retain historical reasoning traces in the prefix and set \texttt{enable\_thinking=True}, so the student generates fresh reasoning for the current turn.
    \item \textbf{Non-thinking.} We strip all historical \texttt{reasoning\_content} and set \texttt{enable\_thinking=False}; the chat template prefills an empty \texttt{<think></think>} placeholder before generation.
    \item \textbf{Cross-mode.} We strip historical \texttt{reasoning\_content} while setting \texttt{enable\_thinking=True}. This trains the student to produce fresh reasoning when earlier turns contain no reasoning traces, reducing brittle few-shot dependence on historical context formats.
\end{itemize}

\subsubsection{Targeted Turn Enhancement}

Alongside standard domain-proportional slicing, we enhance the candidate pool with two targeted categories of high-leverage turns:

\paratitle{Student failure cases.} We explicitly extract turns where the 3B student exhibits clear execution failures across three patterns:

\begin{itemize}[leftmargin=*,nosep]
    \item \textbf{Tool-call errors:} When a student emits an erroneous tool call and receives error feedback from the environment, we select both the turn that issued the faulty call (as a failure turn, teaching the student to avoid the error) and the following assistant turn (as a recovery turn, teaching effective correction from error feedback).
    \item \textbf{Intra-turn repetition:} When the student repeatedly generates the same text segment within a single reply, we mark that turn as a failure turn and slice just before it.
    \item \textbf{Inter-turn repetition:} When consecutive assistant turns repeat identical content and tool calls, we slice after the repeated turns (retaining the preceding repetition inside the prefix $x_i$) so the student learns to recover and break out of repetitive loops.
\end{itemize}

\paratitle{Crucial structural turns.} Guided by task structure priors, we upsample critical decision turns---including \emph{planning}, \emph{summary}, and \emph{finish} turns---as well as turns where the teacher produces long \texttt{content} within one assistant turn (excluding reasoning length), strengthening long-horizon planning and task completion.
As in standard slicing, each selected turn above is converted into a prefix $x_i$ by discarding only the recorded reply at that position, leaving the student to generate a fresh response.

\subsubsection{Capability-Aware Sampling}

Finally, we apply \textbf{Capability-Aware Sampling} over the pooled standard and enhanced candidates. For each candidate prefix $x_i$ and thinking configuration, the training judge model scores pre-generated responses from the 33B teacher and 3B student separately on a $[0, 1]$ scale. We keep only histories where the teacher's static score is at least $0.8$ and the student's static score is at most $0.2$. We then balance the retained prefixes across domains to form the final dataset $\mathcal{D}$, and cache the corresponding 33B teacher responses $y_i^{\mathrm{teacher}}$ for pairwise reward weighting.

\subsection{Reward-Weighted On-Policy Distillation}
\label{sec:rw_opd}

Using the curated prefixes and cached teacher replies from \autoref{sec:opd_data}, we optimize the student by combining dense token-level distillation with response-level pairwise reward weighting.

\subsubsection{Prefix-Conditioned Rollout}
At each training step, we sample a batch of prefixes $\{x_i\}_{i \in \mathcal{B}}$ of size $|\mathcal{B}|$ from $\mathcal{D}$. Given a prefix $x_i$, the sampling student policy $\pi_{\theta_{\mathrm{old}}}$ (the current student parameters held fixed during rollout and batch update) stochastically generates one assistant turn $y_i = (y_{i,1}, \dots, y_{i,T_i}) \sim \pi_{\theta_{\mathrm{old}}}(\cdot \mid x_i)$ with \texttt{temperature=1} and \texttt{top\_p=1}. Each reply contains a thinking block (\texttt{<think>...</think>}), response \texttt{content}, and optional \texttt{tool\_calls}; in non-thinking mode, the empty \texttt{<think></think>} placeholder is prefilled as part of the prompt prefix. Rollout stops once this assistant turn finishes, and any emitted tool calls remain unexecuted during the OPD update. We denote the conditional context at step $t$ as $s_{it} = (x_i, y_{i,<t})$ and let $T_i = |y_i|$ count only the newly sampled response tokens; no direct distillation loss is computed on prefix positions (including template-prefilled tokens).

\subsubsection{Token-Level Distillation}
For each sampled pair $(x_i, y_i)$, we evaluate the token-level log-probability difference of each sampled token $y_{it}$ between the frozen teacher policy $\pi_{\mathrm{teacher}}$ and the sampling student policy $\pi_{\theta_{\mathrm{old}}}$:
\begin{equation}
    d_{it} = \log \pi_{\mathrm{teacher}}(y_{it} \mid s_{it}) - \log \pi_{\theta_{\mathrm{old}}}(y_{it} \mid s_{it}).
    \label{eq:opd_log_diff}
\end{equation}
The raw log-probability difference $d_{it}$ provides a sampled, token-level signal motivated by the reverse KL divergence $\mathrm{KL}\!\left(\pi_{\theta_{\mathrm{old}}}(\cdot \mid s_{it}) \,\|\, \pi_{\mathrm{teacher}}(\cdot \mid s_{it})\right)$, assigning positive values ($d_{it} > 0$) to tokens favored by the teacher, negative values ($d_{it} < 0$) to tokens disfavored by the teacher, and zero ($d_{it} = 0$) when the two policies agree. Evaluating this signal on the student's own rollout supplies dense feedback directly on student-visited states. Because the 33B--3B capacity gap can cause large log-probability spikes on rare tokens, we clip the token-level advantage to stabilize optimization:
\begin{equation}
    A_{it} = \operatorname{clip}\!\left(d_{it},\, -10,\, 10\right).
    \label{eq:opd_advantage}
\end{equation}
Let $\pi_\theta$ denote the trainable student policy being optimized, and define the unclipped token-level importance-sampling (IS) ratio relative to the rollout snapshot $\pi_{\theta_{\mathrm{old}}}$:
\begin{equation}
    \rho_{it}(\theta) = \frac{\pi_\theta(y_{it} \mid s_{it})}{\pi_{\theta_{\mathrm{old}}}(y_{it} \mid s_{it})}.
    \label{eq:opd_is_ratio}
\end{equation}

\subsubsection{Batch-Normalized Reward Weighting}
Student replies within the batch vary substantially in quality. Uniformly weighting every sample spends excessive updates on easy turns the 3B student already handles well, while under-allocating capacity to error-prone turns. We therefore introduce \textbf{Batch-Normalized Reward Weighting}, which assigns higher weights to weaker responses in each batch so they receive stronger teacher correction.

Specifically, for every prefix $x_i$ and its thinking configuration, we reuse the cached 33B teacher reference response $y_i^{\mathrm{teacher}}$ from \autoref{sec:opd_data}, avoiding extra online teacher decoding during training. Conditioned on $x_i$, a judge model $J$ performs pairwise scoring between the student response $y_i$ and the teacher reference $y_i^{\mathrm{teacher}}$, anchoring the assessment to a concrete reference solution and producing a calibrated scalar quality score in $[0, 1]$ (where higher values indicate stronger student quality relative to the teacher):
\begin{equation}
    u_i = J(x_i, y_i, y_i^{\mathrm{teacher}}) \in [0, 1].
    \label{eq:opd_raw_reward}
\end{equation}
As raw judge scores drift upward during training, we apply in-batch min--max normalization over batch $\mathcal{B}$ (with a small constant $\epsilon > 0$ for numerical stability) to preserve relative contrast and stable weight scales across steps, yielding the inverted sample weight:
\begin{equation}
    r_i = \mathcal{N}_{\mathcal{B}}(u_i) = \frac{u_i - \min_{j \in \mathcal{B}} u_j}{\max_{j \in \mathcal{B}} u_j - \min_{j \in \mathcal{B}} u_j + \epsilon} \in [0, 1], \qquad w_i = 1 - r_i.
    \label{eq:opd_weight}
\end{equation}
Averaging first over valid response tokens within each turn (\texttt{seq-mean-token-mean}) and then weighting across the batch $\mathcal{B}$ yields our unified \textbf{Reward-Weighted OPD} objective:
\begin{equation}
    \mathcal{L}_{\mathrm{RW\text{-}OPD}}(\theta) = -\frac{1}{|\mathcal{B}|}\sum_{i \in \mathcal{B}} w_i \left(\frac{1}{T_i}\sum_{t=1}^{T_i} \rho_{it}(\theta) \, A_{it}\right).
    \label{eq:rw_opd_loss}
\end{equation}
Normalizing each sequence by $T_i$ prevents longer replies from dominating the gradient purely by token count, while $w_i = 1 - r_i$ amplifies corrective gradients on weaker student turns and keeps updates gentle on turns the student already performs well.

During optimization, we hold the teacher log-probabilities, sampling-policy log-probabilities, and response weights fixed (detached from backpropagation), so gradients flow solely through $\pi_\theta$ in $\rho_{it}(\theta)$. We accumulate gradients across dynamic microbatches and take a single optimizer update per fresh rollout batch, using the unclipped importance ratio without PPO clipping, reference-model KL penalties, or entropy bonuses. We evaluate the stage-wise gains, cross-version consistency, ablations, and training dynamics of this recipe in \autoref{sec:opd_eval}.

\begin{table}[h]
    \centering
    \caption{Main results of Nanbeige4.3-3B against seven baselines across 41 benchmarks. 
    Within each row, \textbf{bold} and \underline{underline} denote the best and second-best distinct scores (including ties), respectively.}
    \label{tab:nine_models_benchmarks}
    \resizebox{\textwidth}{!}{%
    \begin{tabular}{lcccccccc}
        \toprule
        \multirow{2}{*}{\textbf{Benchmark}}
        & \multicolumn{3}{c}{\textbf{$\leq$4B}}
        & \multicolumn{4}{c}{\textbf{$\leq$15B}}
        & \textbf{Ours} \\
        \cmidrule(lr){2-4} \cmidrule(lr){5-8} \cmidrule(lr){9-9}
        & \shortstack{\textbf{LFM3}\\\textbf{1.7B}}
        & \shortstack{\textbf{MiniCPM5}\\\textbf{2B}}
        & \shortstack{\textbf{Spark}\\\textbf{X2.6-4B}}
        & \shortstack{\textbf{Qwen3.5}\\\textbf{9B}}
        & \shortstack{\textbf{Ornith}\\\textbf{1.5-9B}}
        & \shortstack{\textbf{NeoHorse}\\\textbf{1-9B}}
        & \shortstack{\textbf{MiniCPM5}\\\textbf{15B-A2.5B}}
        & \shortstack{\textbf{Nanbeige}\\\textbf{4.3-3B}} \\
        \midrule
        \multicolumn{9}{c}{\textit{Coding, Software Engineering \& Terminal Tasks}} \\
        \cmidrule(lr){1-9}
        Terminal-Bench 2.1
            & 12.92 & 12.36 & \underline{65.17} & 29.20 & 55.06 & 30.34 & 50.20 & \textbf{68.57} \\
        Terminal-Bench 4.1
            & 0.00 & 0.00 & \underline{1.52} & 0.00 & \underline{1.52} & 0.00 & 0.00 & \textbf{12.15} \\
        SWE-Atlas-QnA
            & 2.42 & 0.81 & 20.16 & 8.06 & \underline{20.60} & 6.45 & 19.35 & \textbf{41.10} \\
        SWE-bench Pro
            & 17.37 & 19.70 & \underline{54.30} & 33.80 & 47.50 & 33.24 & 45.55 & \textbf{67.85} \\
        DeepSWE
            & \underline{0.88} & \underline{0.88} & 0.00 & 0.00 & \underline{0.88} & 0.00 & 0.00 & \textbf{21.24} \\
        NL2Repo
            & 9.66 & 16.04 & \underline{33.91} & 19.70 & 24.65 & 18.09 & 28.68 & \textbf{39.11} \\
        \midrule
        \multicolumn{9}{c}{\textit{Agent Skills \& Tool Use}} \\
        \cmidrule(lr){1-9}
        SkillsBench
            & 4.18 & 8.84 & \underline{34.27} & 8.37 & 26.39 & 11.98 & 31.43 & \textbf{50.68} \\
        Toolathlon-verified
            & 1.85 & 4.63 & 30.60 & 26.85 & \underline{52.78} & 28.70 & 25.22 & \textbf{64.80} \\
        Claw-Eval
            & 45.86 & 30.57 & \underline{60.51} & 47.10 & 46.50 & 47.77 & 54.14 & \textbf{71.97} \\
        AutomationBench
            & 11.83 & 0.40 & \underline{33.67} & 6.87 & 7.05 & 4.17 & 24.67 & \textbf{57.17} \\
        EnterpriseOps-Gym
            & 19.57 & 14.95 & \underline{34.36} & 27.73 & 29.89 & 31.28 & 31.12 & \textbf{43.20} \\
        ALE-CLI v1.1
            & 0.00 & 1.28 & 2.56 & 1.28 & 3.85 & 2.56 & \underline{6.41} & \textbf{10.30} \\
        DeepPlanning
            & 12.08 & 15.83 & 28.54 & 23.13 & \underline{32.50} & 22.29 & 21.67 & \textbf{35.80} \\
        YC-Bench (USD 10k)
            & 11.59 & 2.17 & \underline{27.79} & 0.00 & 26.64 & 26.60 & 0.00 & \textbf{107.20} \\
        \midrule
        \multicolumn{9}{c}{\textit{Professional Work, Office Tasks}} \\
        \cmidrule(lr){1-9}
        WorkBuddy-Bench
            & 21.47 & 33.13 & 49.93 & 32.40 & 23.46 & 38.22 & \underline{52.07} & \textbf{52.19} \\
        WorkspaceBench Lite
            & 24.09 & 22.16 & 34.14 & 38.66 & \underline{45.98} & 38.06 & 28.75 & \textbf{58.17} \\
        BankerToolBench
            & 4.72 & 15.64 & 29.84 & 16.74 & 5.02 & 13.66 & \underline{34.66} & \textbf{41.10} \\
        OfficeQA-Pro v2
            & 0.00 & 0.00 & 1.11 & 1.11 & 0.00 & 2.22 & \underline{3.33} & \textbf{25.56} \\
        SpreadsheetBench v2
            & 0.00 & 1.87 & \underline{10.59} & 0.93 & 3.12 & 0.31 & 9.66 & \textbf{19.70} \\
        GDPval
            & 37.87 & 65.96 & 70.38 & 55.27 & 20.39 & 58.54 & \textbf{74.50} & \underline{71.37} \\
        JobBench
            & 0.52 & 1.52 & \underline{11.61} & 2.16 & 8.13 & 2.62 & 7.67 & \textbf{16.35} \\
        JobBench-easy
            & 14.51 & 22.84 & \underline{45.47} & 19.41 & 43.74 & 24.66 & 42.24 & \textbf{50.53} \\
        APEX-Agents v1.1
            & 5.69 & 2.92 & \underline{15.42} & 8.33 & 12.08 & 6.25 & 4.17 & \textbf{20.80} \\
        FinFIRST
            & 0.00 & 1.41 & \underline{32.55} & 1.28 & 1.22 & 1.38 & 19.20 & \textbf{50.79} \\
        HarveyLAB
            & 0.00 & 0.00 & \underline{4.87} & 2.25 & 0.00 & 1.47 & 3.41 & \textbf{10.16} \\
        \midrule
        \multicolumn{9}{c}{\textit{Web Search \& Deep Research}} \\
        \cmidrule(lr){1-9}
        DRACO
            & 22.18 & 14.21 & 44.33 & 29.51 & 18.07 & \underline{46.94} & 46.39 & \textbf{64.22} \\
        BrowseComp-ZH
            & 15.84 & 23.80 & 39.18 & 42.27 & 38.34 & 48.74 & \underline{49.57} & \textbf{54.76} \\
        BrowseComp
            & 13.58 & 22.68 & \underline{41.30} & 27.77 & 20.67 & 33.68 & 34.77 & \textbf{48.83} \\
        xbench-DeepSearch-2510
            & 18.81 & 26.51 & 34.48 & 30.09 & 29.08 & 37.67 & \underline{39.27} & \textbf{50.62} \\
        HLE w/ search
            & 19.17 & 21.92 & 26.43 & 31.12 & 30.89 & 33.09 & \underline{34.58} & \textbf{44.41} \\
        DeepResearchBench II
            & 18.72 & 14.70 & 32.53 & 30.38 & 36.78 & 28.38 & \underline{39.54} & \textbf{40.48} \\
        ResearchRubrics
            & 30.07 & 23.85 & 45.73 & 43.92 & \underline{53.08} & 44.86 & 51.48 & \textbf{55.63} \\
        FrontierFinance
            & 9.99 & 14.22 & 35.94 & 27.60 & 23.70 & 30.47 & \underline{44.58} & \textbf{49.40} \\
        \midrule
        \multicolumn{9}{c}{\textit{Knowledge \& Reasoning}} \\
        \cmidrule(lr){1-9}
        GPQA Diamond
            & 63.37 & 70.20 & 77.10 & 81.70 & 86.40 & 83.76 & \underline{86.87} & \textbf{89.40} \\
        AIME 2026
            & 68.33 & 86.50 & 89.30 & 88.20 & 80.92 & 90.85 & \textbf{95.20} & \underline{95.08} \\
        HMMT
            & 42.42 & 63.80 & 81.30 & 70.80 & 65.15 & 60.60 & \textbf{84.85} & \underline{82.81} \\
        IMO
            & 53.23 & 56.68 & 75.20 & 69.50 & 70.70 & 67.04 & \textbf{79.50} & \underline{75.94} \\
        LiveCodeBench v6
            & 73.46 & 69.10 & 78.90 & 69.29 & 47.43 & 65.14 & \textbf{88.55} & \underline{80.15} \\
        SciCode
            & 26.84 & 24.31 & 26.30 & 32.70 & 28.82 & 32.23 & \underline{39.58} & \textbf{42.61} \\
        AA-LCR
            & 52.83 & 59.44 & 67.30 & 70.28 & 65.94 & 66.20 & \underline{72.25} & \textbf{79.12} \\
        MLCR
            & 38.05 & 34.63 & 69.27 & \textbf{73.17} & 56.10 & 68.29 & 62.44 & \underline{72.68} \\
        \bottomrule
    \end{tabular}%
    }
\end{table}

\section{Evaluation}

We conduct a comprehensive evaluation of Nanbeige4.3-3B to assess not only its peak benchmark performance, but also its practical robustness, deployment efficiency, and the empirical drivers of its post-training gains. We begin with a broad comparison against compact ($\leq$4B) and substantially larger ($\leq$15B) open-weight baselines across 41 benchmarks spanning coding and software engineering, tool use, professional office work, deep research, and foundational reasoning. We then evaluate whether these agentic strengths transfer reliably across heterogeneous agent harnesses covering office workflows, web search, and research report synthesis. Next, targeting latency-sensitive and local deployment scenarios, we examine Nanbeige4.3-3B in non-thinking mode---operating without explicit reasoning traces under constrained token budgets---against thinking-enabled peers. Finally, we dissect the contribution of our OPD stage through controlled diagnostics covering post-training stage progression, diverse model versions, data and objective ablations, and training dynamics.

\subsection{Main Results}

\subsubsection{Benchmarks and Baselines}

To thoroughly evaluate Nanbeige4.3-3B across real-world agentic environments and foundational academic tasks, \autoref{tab:nine_models_benchmarks} compares our model against seven open-weight baselines spanning compact ($\leq$4B) and larger ($\leq$15B) parameter scales across 41 benchmarks in five capability domains:

\begin{itemize}[leftmargin=*,nosep]
    \item \textbf{Coding, Software Engineering \& Terminal Tasks:} Evaluates end-to-end repository debugging, issue resolution, and command-line execution on Terminal-Bench 2.1 and Terminal-Bench 4.1~\cite{merrill2026terminalbench}, SWE-Atlas-QnA~\cite{scale2026sweatlas}, SWE-bench Pro~\cite{deng2025swebenchpro}, DeepSWE~\cite{datacurve2026deepswe}, and NL2Repo~\cite{ding2025nl2repobench}.
    
    \item \textbf{Agent Skills \& Tool Use:} Assesses tool use, environment interaction, and planning on SkillsBench~\cite{li2026skillsbench}, Toolathlon-verified~\cite{li2025toolathlon}, Claw-Eval~\cite{ye2026claw}, AutomationBench~\cite{zapier2026automationbench}, EnterpriseOps-Gym~\cite{malay2026enterpriseopsgym}, Agents' Last Exam (ALE-CLI)~\cite{sun2026agentslastexam}, DeepPlanning~\cite{zhang2026deepplanning}, and YC-Bench~\cite{he2026ycbench}.

    \item \textbf{Professional Work \& Office Tasks:} Covers document, spreadsheet, finance, and legal workflows on WorkBuddy-Bench~\cite{tencent2026workbuddybench}, WorkspaceBench Lite~\cite{tang2026workspacebench}, BankerToolBench~\cite{lau2026bankertoolbench}, OfficeQA-Pro v2~\cite{opsahlong2026officeqa,databricks2026officeqaprov2}, SpreadsheetBench v2~\cite{zhu2026spreadsheetbench2}, GDPval~\cite{fry2025gdpval}, JobBench and JobBench-easy~\cite{li2026jobbench}, APEX-Agents v1.1~\cite{vidgen2026apexagents,mercor2026apexagents11}, FinFIRST~\cite{wang2026finfirst}, and HarveyLAB~\cite{grupen2026lab}.

    \item \textbf{Web Search \& Deep Research:} Tests web retrieval, navigation, and report synthesis on DRACO~\cite{zhong2026draco}, BrowseComp~\cite{wei2025browsecomp}, BrowseComp-ZH~\cite{zhou2025browsecomp}, xbench-DeepSearch-2510~\cite{chen2025xbenchtrackingagentsproductivity}, HLE with search~\cite{phan2025humanitysexam}, DeepResearchBench II~\cite{li2026deepresearchbenchii}, ResearchRubrics~\cite{sharma2025researchrubrics}, and FrontierFinance~\cite{zhang2026frontierfinance}.

    \item \textbf{Knowledge \& Reasoning:} Evaluates scientific knowledge, competition math, programming, and long-context reasoning on GPQA Diamond~\cite{rein2023gpqagraduatelevelgoogleproofqa}, MathArena (AIME 2026, HMMT)~\cite{dekoninck2026matharena}, IMO~\cite{luong2025towards}, LiveCodeBench v6~\cite{jain2024livecodebenchholisticcontaminationfree}, SciCode~\cite{tian2024scicode}, AA-LCR~\cite{artificialanalysis2025aalcr}, and MLCR~\cite{wisedocs2026mlcr}.
\end{itemize}

We benchmark Nanbeige4.3-3B against seven representative open-weight models spanning two parameter scales. For compact models ($\leq$4B), we compare against LFM3-1.7B~\cite{agarwal2026lfm3}, MiniCPM5-2B~\cite{minicpm4}, and Spark-X2.6-4B~\cite{spark2026x26}. For larger models ($\leq$15B), we include Qwen3.5-9B~\cite{qwen3.5}, Ornith-1.5-9B~\cite{ornith_1_5}, NeoHorse-1-9B~\cite{neohorse2026}, and MiniCPM5-15B-A2.5B~\cite{minicpm4} (a sparse MoE model with 15B total and 2.5B active parameters). All models in \autoref{tab:nine_models_benchmarks} are evaluated with thinking enabled under their recommended inference settings and unified benchmark protocols; detailed evaluation configurations are provided in \autoref{app:evaluation}.

\subsubsection{Overall Performance}

With only 3B non-embedding parameters, Nanbeige4.3-3B outperforms all $\leq$4B baselines across the entire 41-benchmark suite by a wide margin and takes the overall lead over substantially larger 9B and 15B models (\autoref{tab:nine_models_benchmarks}). Its advantage is especially pronounced on interactive, multi-step agentic workloads---spanning software engineering, tool use, professional office workflows, and deep web research---where it consistently leads across nearly every evaluated benchmark. Even on high-difficulty, long-horizon tasks such as DeepSWE, Terminal-Bench 4.1, OfficeQA-Pro v2, and ALE-CLI v1.1, where most baselines stall or score near zero, Nanbeige4.3-3B still completes a subset of these tasks end-to-end.

Importantly, these agentic strengths do not come at the expense of foundational knowledge and reasoning. Across scientific QA, competition mathematics, competitive programming, and long-context comprehension, Nanbeige4.3-3B surpasses every $\leq$4B baseline while rivaling or outperforming much larger 9B and 15B models. Together, these results show that teacher-guided OPD followed by RL enables a compact 3B model to bridge large parameter gaps and deliver balanced, state-of-the-art performance across both real-world agentic tasks and core reasoning benchmarks.

\subsection{Generalization Across Harnesses and Inference Modes}

While standardized benchmarks establish peak capability under fixed evaluation protocols, practical agent usage requires a model to remain reliable across different execution scaffolds and to adapt to varying latency constraints. In this section, we evaluate Nanbeige4.3-3B along two complementary dimensions of operational generalization: its robustness across heterogeneous agent harnesses and its effectiveness in fast, non-thinking mode for everyday local professional work.

\subsubsection{Cross-Harness Generalization}


Agentic performance is often sensitive to the underlying execution scaffold, as differences in tool-calling interfaces, prompt conventions, and interaction loops can cause models overfitted to a single harness to degrade sharply elsewhere. To verify that Nanbeige4.3-3B's capabilities transfer reliably across environments, we evaluate it alongside Spark-X2.6-4B, Qwen3.5-9B, and MiniCPM5-15B-A2.5B across three heterogeneous agent harnesses: CodeBuddy Code~\cite{tencent2026workbuddy}, DeepSeek Harness~\cite{deepseek2026harness}, and Claude Code~\cite{anthropic2025claudecode}. These evaluations span three distinct agentic domains: professional office work (JobBench~\cite{li2026jobbench}), web search (BrowseComp~\cite{wei2025browsecomp}), and research report synthesis (DRACO~\cite{zhong2026draco}).

As shown in \autoref{tab:multi_harness}, Nanbeige4.3-3B ranks first across all nine benchmark--harness combinations as well as on every cross-harness average, outperforming both Spark-X2.6-4B and substantially larger 9B and 15B baselines by clear margins. 
These results confirm that its gains reflect generalizable tool-use and planning competence rather than scaffold-specific overfitting, enabling seamless integration into diverse local agent workflows.

\begin{table}[t]
    \centering
    \caption{Cross-harness evaluation of Nanbeige4.3-3B and three baselines (4B--15B) on three agentic benchmarks (JobBench, BrowseComp, and DRACO) across three heterogeneous agent harnesses: CodeBuddy Code, DeepSeek Harness, and Claude Code. Within each row, \textbf{bold} and \underline{underline} mark the best and second-best distinct scores, respectively.}
    \label{tab:multi_harness}
    \resizebox{\textwidth}{!}{%
    \begin{tabular}{llcccc}
        \toprule
        \textbf{Benchmark} & \textbf{Harness}
        & \makecell{\textbf{Spark-X2.6-4B}}
        & \makecell{\textbf{Qwen3.5-9B}}
        & \makecell{\textbf{MiniCPM5-15B-A2.5B}}
        & \textbf{Nanbeige4.3-3B} \\
        \midrule
        \multirow{4}{*}{JobBench}
        & CodeBuddy Code     & \underline{8.26} & 1.23 & 5.99 & \textbf{14.93} \\
        & DeepSeek Harness           & 8.20 & 1.68 & \underline{9.84} & \textbf{12.30} \\
        & Claude Code   & \underline{11.61} & 2.16 & 7.67 & \textbf{16.35} \\
        \cmidrule(lr){2-6}
        & \textit{Avg.} & \underline{9.36} & 1.69 & 7.83 & \textbf{14.53} \\
        \midrule
        \multirow{4}{*}{BrowseComp}
        & CodeBuddy Code     & \underline{31.53} & 15.57 & 30.86 & \textbf{45.39} \\
        & DeepSeek Harness           & 31.40 & 26.09 & \underline{34.52} & \textbf{50.40} \\
        & Claude Code   & \underline{41.30} & 27.77 & 34.77 & \textbf{48.83} \\
        \cmidrule(lr){2-6}
        & \textit{Avg.} & \underline{34.74} & 23.14 & 33.38 & \textbf{48.21} \\
        \midrule
        \multirow{4}{*}{DRACO}
        & CodeBuddy Code     & \underline{50.18} & 28.32 & 42.58 & \textbf{57.60} \\
        & DeepSeek Harness           & 51.83 & 31.09 & \underline{55.64} & \textbf{61.54} \\
        & Claude Code   & 44.33 & 29.51 & \underline{46.39} & \textbf{64.22} \\
        \cmidrule(lr){2-6}
        & \textit{Avg.} & \underline{48.78} & 29.64 & 48.20 & \textbf{61.12} \\
        \bottomrule
    \end{tabular}
    }
\end{table}

\begin{table}[h]
    \centering
    \newcommand{\NBGRefScore}[1]{%
        \tikz[baseline=(score.base)]\node[draw=black!38,
          dash pattern=on 1.4pt off 1.2pt,line width=.35pt,
          minimum width=3.6em,inner xsep=2pt,inner ysep=.6pt]
          (score) {\textit{#1}};}
    \caption{Performance of Nanbeige4.3-3B in \textbf{Non-Thinking} mode against $\leq$4B thinking baselines across 19 benchmarks covering local, cross-industry professional work (office productivity, finance, legal, and multi-occupation workflows) as well as web search and deep research. Dashed boxes show Nanbeige4.3-3B (\textbf{Thinking}) scores for reference and are excluded from ranking; among the remaining four columns, \textbf{bold} and \underline{underline} denote the best and second-best distinct scores per row (including ties), respectively.}
    \label{tab:non_thinking}
    \resizebox{\textwidth}{!}{%
    \begin{tabular}{lccccc}
        \toprule
        \multirow{3}{*}{\textbf{Benchmark}}
        & \multicolumn{3}{c}{\textbf{Baselines ($\leq$4B)}}
        & \multicolumn{2}{c}{\textbf{Ours}} \\
        \cmidrule(lr){2-4} \cmidrule(lr){5-6}
        & \textbf{LFM3-1.7B}
        & \textbf{MiniCPM5-2B}
        & \textbf{Spark-X2.6-4B}
        & \textbf{Nanbeige4.3-3B}
        & \textbf{Nanbeige4.3-3B} \\
        & \cellcolor[HTML]{FBEAEA}Thinking & \cellcolor[HTML]{FBEAEA}Thinking & \cellcolor[HTML]{FBEAEA}Thinking & \cellcolor[HTML]{FBEAEA}Thinking & \cellcolor[HTML]{E5F3E8}Non-Thinking \\
        \midrule
        \multicolumn{6}{c}{\textit{Professional Work, Office Tasks}} \\
        \cmidrule(lr){1-6}
        WorkspaceBench Lite
            & 24.09 & 22.16 & \underline{34.14} & \NBGRefScore{58.17} & \textbf{50.41} \\
        BankerToolBench
            & 4.72 & 15.64 & \underline{29.84} & \NBGRefScore{41.10} & \textbf{34.52} \\
        WorkBuddy-Bench
            & 21.47 & \underline{33.13} & \textbf{49.93} & \NBGRefScore{52.19} & 30.89 \\
        OfficeQA-Pro v2
            & 0.00 & 0.00 & \underline{1.11} & \NBGRefScore{25.56} & \textbf{6.67} \\
        SpreadsheetBench v2
            & 0.00 & 1.87 & \underline{10.59} & \NBGRefScore{19.70} & \textbf{11.84} \\
        GDPval
            & 37.87 & \underline{65.96} & \textbf{70.38} & \NBGRefScore{71.37} & 62.35 \\
        JobBench
            & 0.52 & 1.52 & \textbf{11.61} & \NBGRefScore{16.35} & \underline{9.19} \\
        JobBench-easy
            & 14.51 & 22.84 & \textbf{45.47} & \NBGRefScore{50.53} & \underline{42.96} \\
        APEX-Agents v1.1
            & 5.69 & 2.92 & \textbf{15.42} & \NBGRefScore{20.80} & \underline{5.83} \\
        FinFIRST
            & 0.00 & 1.41 & \textbf{32.55} & \NBGRefScore{50.79} & \underline{28.89} \\
        HarveyLAB
            & 0.00 & 0.00 & \underline{4.87} & \NBGRefScore{10.16} & \textbf{7.07} \\
        \midrule
        \multicolumn{6}{c}{\textit{Web Search \& Deep Research}} \\
        \cmidrule(lr){1-6}
        DRACO
            & 22.18 & 14.21 & \underline{44.33} & \NBGRefScore{64.22} & \textbf{60.10} \\
        BrowseComp-ZH
            & 15.84 & 23.80 & \underline{39.18} & \NBGRefScore{54.76} & \textbf{41.81} \\
        BrowseComp
            & 13.58 & 22.68 & \textbf{41.30} & \NBGRefScore{48.83} & \underline{37.07} \\
        xbench-DeepSearch-2510
            & 18.81 & 26.51 & \underline{34.48} & \NBGRefScore{50.62} & \textbf{36.62} \\
        HLE w/ search
            & 19.17 & 21.92 & \underline{26.43} & \NBGRefScore{44.41} & \textbf{26.93} \\
        DeepResearchBench II
            & 18.72 & 14.70 & \underline{32.53} & \NBGRefScore{40.48} & \textbf{40.66} \\
        ResearchRubrics
            & 30.07 & 23.85 & \underline{45.73} & \NBGRefScore{55.63} & \textbf{48.57} \\
        FrontierFinance
            & 9.99 & 14.22 & \underline{35.94} & \NBGRefScore{49.40} & \textbf{43.85} \\
        \midrule
        \multicolumn{6}{c}{\textit{Average}} \\
        \cmidrule(lr){1-6}
        \textit{Avg.}
             & 13.54 & 17.33 & \underline{31.89} & \NBGRefScore{43.42} & \textbf{32.96} \\
        \bottomrule
    \end{tabular}%
    }
\end{table}

\subsubsection{Non-Thinking Mode for Local Professional Work}


For everyday on-device assistance, lengthy explicit reasoning traces often introduce unnecessary latency and token overhead. Nanbeige4.3-3B supports a faster \textbf{Non-Thinking} mode that bypasses explicit thought generation and directly emits tool calls or responses. \autoref{tab:non_thinking} evaluates this mode on 19 benchmarks covering local professional work across industries (office productivity, spreadsheets, finance, legal analysis, and multi-occupation workflows), and web search and deep research.

Even without test-time thinking, Nanbeige4.3-3B outperforms all $\leq$4B thinking-enabled baselines on average across the 19 benchmarks, ranking first on the majority of evaluated tasks and establishing clear leads across web search, deep research, and key workplace suites such as WorkspaceBench Lite, BankerToolBench, OfficeQA-Pro v2, SpreadsheetBench v2, and HarveyLAB. Relative to its own \textbf{Thinking} reference scores, Non-Thinking mode preserves reliable end-to-end execution quality while enabling rapid, responsive interaction. 

\subsection{Analysis of On-Policy Distillation}
\label{sec:opd_eval}

While the preceding subsections evaluate the final released Nanbeige4.3-3B model against external baselines across diverse benchmarks, harnesses, and inference modes, we now isolate the empirical contribution of the On-Policy Distillation stage (\autoref{sec:opd}) within our post-training pipeline. To examine how OPD improves model performance on multi-turn tasks, we evaluate intermediate training checkpoints and controlled ablations across six long-horizon agentic benchmarks spanning three domains: \textbf{Cowork} (GDPval, JobBench-easy), \textbf{DeepSearch} (BrowseComp, xbench-DeepSearch-2510), and \textbf{Code} (Terminal-Bench 2.1, SWE-Atlas-QnA).

\subsubsection{Post-Training Stage Progression}

\autoref{tab:posttrain_results} tracks performance across our post-training pipeline from the SFT checkpoint through OPD and subsequent RL on all six benchmarks. Two clear patterns emerge. First, scores improve monotonically from \texttt{SFT} to \texttt{SFT + OPD} and again to \texttt{SFT + OPD + RL} on every benchmark, confirming consistent cross-domain gains across Cowork, DeepSearch, and Code. Second, on every benchmark, the performance gains introduced by OPD are consistently larger than the additional gains from the subsequent RL stage. Nevertheless, RL continues to deliver substantial improvements on top of the distilled policy.

\begin{table}[t]
    \centering
    \caption{Post-training progression of Nanbeige4.3-3B across SFT, SFT + OPD, and SFT + OPD + RL on six benchmarks, together with stage-wise and cumulative gains ($\Delta$, in points).}
    \label{tab:posttrain_results}
    \small
    \setlength{\tabcolsep}{4pt}
    \renewcommand{\arraystretch}{1.05}
    \resizebox{\linewidth}{!}{%
    \begin{tabular}{lcccccc}
        \toprule
        \textbf{Training Stage}
        & \textbf{GDPval}
        & \textbf{JobBench-easy}
        & \textbf{BrowseComp}
        & \makecell{\textbf{xbench-}\\\textbf{DeepSearch-2510}}
        & \makecell{\textbf{Terminal-Bench}\\\textbf{2.1}}
        & \makecell{\textbf{SWE-Atlas-}\\\textbf{QnA}} \\
        \midrule
        SFT
            & 24.36 & 36.12 & 40.58 & 35.72 & 48.20 & 29.14 \\
        SFT + OPD
            & 51.92 & 47.27 & 45.66 & 43.60 & 60.95 & 37.95 \\
        \textbf{SFT + OPD + RL}
            & \textbf{71.37} & \textbf{50.53} & \textbf{48.83} & \textbf{50.62} & \textbf{68.57} & \textbf{41.10} \\
        \midrule
        \multicolumn{7}{l}{\textit{Stage-wise gains} ($\Delta$, in points)} \\
        \quad + OPD (vs.\ SFT)
            & +27.56 & +11.15 & +5.08 & +7.88 & +12.75 & +8.81 \\
        \quad + RL (vs.\ SFT + OPD)
            & +19.45 & +3.26 & +3.17 & +7.02 & +7.62 & +3.15 \\
        \quad Cumulative (vs.\ SFT)
            & \textbf{+47.01} & \textbf{+14.41} & \textbf{+8.25} & \textbf{+14.90} & \textbf{+20.37} & \textbf{+11.96} \\
        \bottomrule
    \end{tabular}%
    }
\end{table}

\subsubsection{OPD Across Model Versions}

\begin{table}[t]
    \centering
    \caption{Effectiveness of OPD across three Nanbeige4.3-3B SFT model versions (v1, v2, and v3) spanning a wide range of initial capabilities across successive development iterations. Each version is evaluated before and after OPD on six benchmarks. }
    \label{tab:opd_across_versions}
    \small
    \setlength{\tabcolsep}{4pt}
    \renewcommand{\arraystretch}{1.05}
    \resizebox{0.95\linewidth}{!}{%
    \begin{tabular}{lcccccc}
        \toprule
        \textbf{Model Version}
        & \textbf{GDPval}
        & \textbf{JobBench-easy}
        & \textbf{BrowseComp}
        & \makecell{\textbf{xbench-}\\\textbf{DeepSearch-2510}}
        & \makecell{\textbf{Terminal-Bench}\\\textbf{2.1}}
        & \makecell{\textbf{SWE-Atlas-}\\\textbf{QnA}} \\
        \midrule
        Nanbeige4.3-3B-v1
            & 2.86 & 10.19 & 15.88 & 12.95 & 28.74 & 15.35 \\
        \quad + OPD
            & \textbf{38.43} & \textbf{32.85} & \textbf{26.25} & \textbf{24.25} & \textbf{50.39} & \textbf{27.43} \\
        \midrule
        Nanbeige4.3-3B-v2
            & 7.69 & 15.28 & 21.48 & 29.19 & 36.32 & 22.92 \\
        \quad + OPD
            & \textbf{48.23} & \textbf{36.28} & \textbf{34.22} & \textbf{40.93} & \textbf{57.61} & \textbf{35.07} \\
        \midrule
        Nanbeige4.3-3B-v3
            & 24.36 & 36.12 & 40.58 & 35.72 & 48.20 & 29.14 \\
        \quad + OPD
            & \textbf{51.92} & \textbf{47.27} & \textbf{45.66} & \textbf{43.60} & \textbf{60.95} & \textbf{37.95} \\
        \bottomrule
    \end{tabular}%
    }
\end{table}

To verify that OPD gains are not tied to a single starting policy, we apply our OPD recipe to three development versions of the 3B model---Nanbeige4.3-3B-v1, Nanbeige4.3-3B-v2, and Nanbeige4.3-3B-v3 (hereafter v1, v2, and v3)---pairing each version with its own pre-OPD baseline (\autoref{tab:opd_across_versions}). All three versions improve consistently across every benchmark. Notably, OPD continues to deliver substantial gains even from the strongest starting point (v3), which achieves the highest post-OPD score on all six tasks. These results confirm that OPD provides reliable improvements across models with different starting capabilities.

\subsubsection{Ablations}

\begin{table}[t]
    \centering
    \caption{Reward-Weighted OPD ablations for Nanbeige4.3-3B-v1. The first two rows use the v1 baseline and v1 + OPD reference scores. Parentheses give point differences from OPD.}
    \label{tab:opd_ablations}
    \small
    \setlength{\tabcolsep}{5pt}
    \renewcommand{\arraystretch}{1.05}
    \resizebox{\linewidth}{!}{%
    \begin{tabular}{lcccccc}
        \toprule
        \textbf{Variant}
        & \textbf{GDPval}
        & \textbf{JobBench-easy}
        & \textbf{BrowseComp}
        & \makecell{\textbf{xbench-}\\\textbf{DeepSearch-2510}}
        & \makecell{\textbf{Terminal-Bench}\\\textbf{2.1}}
        & \makecell{\textbf{SWE-Atlas-}\\\textbf{QnA}} \\
        \midrule
        Nanbeige4.3-3B-v1 (Baseline)
            & 2.86 & 10.19 & 15.88 & 12.95 & 28.74 & 15.35 \\
        \quad + OPD
            & 38.43 & 32.85 & 26.25 & 24.25 & 50.39 & 27.43 \\
        \midrule
        \multicolumn{7}{l}{\textit{Data Ablations}} \\
        \quad w/o Hybrid-Thinking Mixing
            & 34.18 (-4.25) & 30.54 (-2.31) & 24.71 (-1.54) & 23.85 (-0.40) & 51.09 (+0.70) & 25.43 (-2.00) \\
        \quad w/o Targeted Turn Enhancement
            & 37.68 (-0.75) & 31.88 (-0.97) & 26.84 (+0.59) & 22.79 (-1.46) & 46.89 (-3.50) & 27.31 (-0.12) \\
        \quad w/o Capability-Aware Sampling
            & 35.36 (-3.07) & 32.38 (-0.47) & 23.64 (-2.61) & 21.26 (-2.99) & 46.01 (-4.38) & 28.21 (+0.78) \\
        \midrule
        \multicolumn{7}{l}{\textit{Objective Ablation}} \\
        \quad w/o Reward Weighting
            & 35.25 (-3.18) & 31.99 (-0.86) & 25.46 (-0.79) & 24.03 (-0.22) & 49.70 (-0.69) & 26.51 (-0.92) \\
        \bottomrule
    \end{tabular}%
    }
\end{table}

To isolate the contribution of each data-construction stage and our reward-weighting objective, we conduct controlled ablations starting from Nanbeige4.3-3B-v1 (\autoref{tab:opd_ablations}). All variants share the same base checkpoint, training step budget, batch size, optimizer hyperparameters, and evaluation protocol across the same six benchmarks, modifying one component at a time:
\begin{itemize}[leftmargin=*,nosep]
    \item \texttt{w/o Hybrid-Thinking Mixing}: uses only the standard thinking format, retaining historical reasoning traces and enabling reasoning for the current reply (\texttt{enable\_thinking=True});
    \item \texttt{w/o Targeted Turn Enhancement}: retains standard trajectory slicing while omitting the extra turns drawn from student failure cases and crucial structural turns;
    \item \texttt{w/o Capability-Aware Sampling}: samples the same number of turns directly from the candidate pool, skipping teacher--student score filtering and subsequent domain balancing;
    \item \texttt{w/o Reward Weighting}: assigns uniform unit weights ($w_i = 1$) to every sampled reply while keeping the teacher's token-level distillation signal unchanged.
\end{itemize}

\autoref{tab:opd_ablations} shows clear, complementary contributions across both data curation and reward weighting. On the data side, each stage addresses distinct aspects of downstream performance: removing \textbf{Capability-Aware Sampling} produces the sharpest degradations on Terminal-Bench 2.1, xbench-DeepSearch-2510, and BrowseComp, highlighting the value of selecting histories where the teacher substantially outperforms the student, while maintaining balanced domain coverage; removing \textbf{Hybrid-Thinking Mixing} yields the largest declines on GDPval, JobBench-easy, and SWE-Atlas-QnA, validating cross-mode prefix mixing; and omitting \textbf{Targeted Turn Enhancement} degrades five of the six benchmarks---most notably Terminal-Bench 2.1 and xbench-DeepSearch-2510---with only a slight trade-off on BrowseComp. 
On the objective side, removing reward weighting (\texttt{w/o Reward Weighting})
degrades all six benchmarks relative to the full model. Token-level distillation
alone still lifts every benchmark above the v1 baseline, but batch-normalized
reward weighting is what delivers the consistent additional gain, with no
cross-task trade-offs.

\begin{figure}[t]
    \centering
    \includegraphics[width=\linewidth]{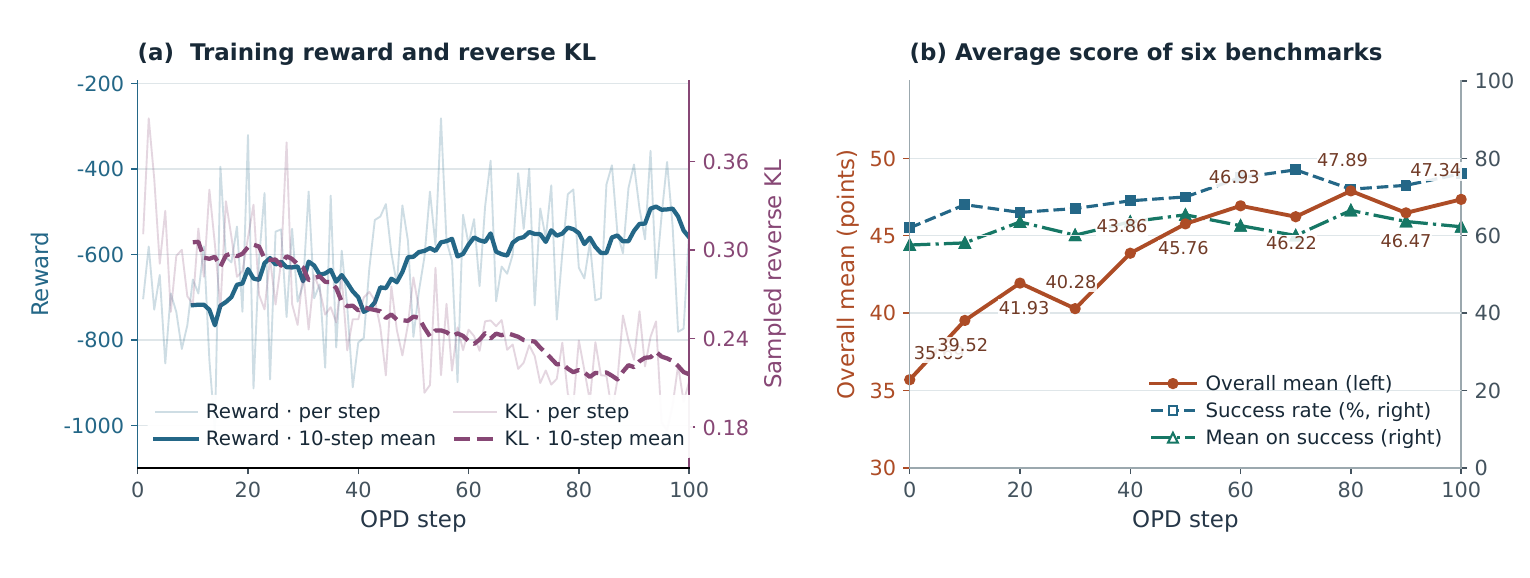}
    \vspace{-10pt}
    \caption{Training dynamics and intermediate evaluation over the first 100 OPD steps. \textbf{(a)} Per-step and 10-step rolling mean of training reward (summed advantage per response, left axis) and sampled reverse KL divergence in nats per token (right axis). \textbf{(b)} End-to-end evaluation on six benchmarks tracked during training, decomposing overall mean score (left axis) into task success rate and conditional mean score on succeeded tasks (right axis).}
    \label{fig:opd_training_dynamics}
\end{figure}

\subsubsection{Training Dynamics and Behavioral Analysis}

\autoref{fig:opd_training_dynamics} tracks the optimization trajectory and downstream
evaluation performance over the first 100 OPD steps. In panel~(a), despite expected step-level fluctuations, the 10-step rolling mean of the training reward (summed per-response advantage) trends upward overall while the sampled reverse KL divergence declines steadily, indicating stable token-level alignment of the student policy toward the 33B teacher.
Notably, downstream evaluation performance rises sharply as the reverse KL divergence decreases from 0.30 to 0.24, after which it begins to fluctuate.
Interestingly, prior work~\cite{ma2026mopd} reports that a sufficiently small initial teacher--student reverse KL is required, whereas our setting starts from an initial KL of about 0.30 and still improves rapidly.

Panel~(b) confirms that this optimization progress transfers cleanly to end-to-end agentic evaluation across the six benchmarks. The overall mean rises rapidly during early training and consolidates at a substantially higher plateau without late-stage degradation. Decomposing this progression reveals concurrent gains in both task completion (\emph{Success rate}) and conditional response quality (\emph{Mean on success}), showing that OPD not only enables the compact model to finish more multi-turn tasks, but also improves the quality of its completed solutions. Taken together, these dynamics demonstrate that OPD converges reliably and provides a strong initialization for subsequent online RL.

\section{Conclusion}



In this report, we present Nanbeige4.3-3B, showing that cross-scale On-Policy Distillation (OPD) from a much larger same-family teacher (Nanbeige4.3-33B) unlocks strong long-horizon agentic capabilities at a 3B non-embedding parameter budget. Positioned between SFT and RL, our OPD framework combines two complementary stages. First, our data curation pipeline slices trajectories into prefixes with hybrid-thinking mixing, applies targeted turn enhancement over student failure cases and crucial turns, and uses capability-aware sampling to keep high-value prefixes. Second, Reward-Weighted OPD pairs dense token-level distillation with batch-normalized reward weighting to focus updates on weaker student responses.

Empirically, OPD yields substantial standalone gains across model versions and provides a strong initialization for subsequent RL. Across 41 benchmarks, Nanbeige4.3-3B outperforms all $\leq$4B baselines and leads larger 9B and 15B models overall. It also generalizes reliably across diverse agent harnesses and, in fast non-thinking mode, surpasses thinking-enabled $\leq$4B peers on average across local professional work and deep research.

Looking ahead, we will study data scaling laws and stronger distillation objectives for cross-scale OPD. Beyond distillation, we plan to explore architectures that improve both inference efficiency and capability, expand mid-training data, and scale RL environments and tasks for compact agents.

\newpage

\bibliographystyle{plain} 
\bibliography{references}
\newpage
\appendix
\section{Author List}

Authors are listed in \textbf{alphabetical order by first name}. Yang Song is the corresponding author and can be reached at \texttt{songyang@kanzhun.com}.

Chen Yang, Chengrui Huang, Fufeng Lan, Hanhui Chen, Hao Zhou, Haojia Lin, Jianyong Xia, Jiaying Zhu, Jinlin Niu, Kai Wang, Li Wang, Muxuan Li, Qibin Jin, Qiliang Liang, Ran Le, Tao Gu, Tao Zhang, Tianyu Luo, Weizheng Gu, Yang Song\textsuperscript{\dag}, Yun Xing, Yuntao Wen, Zetian Zhang, Ziyao Xu, Zongchao Chen, Zongqiang Li

\section{Evaluation Settings}
\label{app:evaluation}

\subsection{General Inference Settings}

Unless otherwise specified, we evaluate Nanbeige4.3-3B with the following configuration:

\begin{itemize}[leftmargin=1.5em, itemsep=0.2em, topsep=0.4em]
    \item Temperature: 0.6 for reasoning evaluations; 1.0 by default for agentic evaluations
    \item Top-p: 0.95
    \item Top-k: 20
    \item Context Window: 512k tokens
\end{itemize}

\subsection{Search Leakage Controls}
\label{app:search-leakage-controls}

To prevent agents from retrieving published benchmark items, solutions, or trajectories instead of solving tasks from public evidence, we apply pre-exposure leakage controls during retrieval. All filters rely solely on the question text and source metadata, without accessing reference answers:

\begin{enumerate}[leftmargin=*,nosep]
    \item \textbf{Tool restrictions.}
    Agents have access only to a fixed Serper search endpoint, a public webpage/PDF reader, and an offline Python sandbox restricted to numerical and statistical computation (with file I/O, network requests, and subprocesses disabled).

    \item \textbf{Source and URL screening.}
    We block known leakage URLs, dataset hosts and mirrors (e.g., Hugging Face), benchmark identifiers, dataset/archive file extensions, and embedded links. Direct fetching permits only public HTTP/HTTPS targets and re-validates every redirect.

    \item \textbf{Question-reproduction detection.}
    Retrieved text is normalized (Unicode normalization, HTML/URL decoding, and lowercasing) and tokenized into contiguous ASCII alphanumeric sequences and individual Chinese characters. Any result or document matching a contiguous 10-token span of the question, or containing explicit benchmark names or answer-key markers, is excluded.

    \item \textbf{Search-result and snippet filtering.}
    Every search record (organic results, answer boxes, knowledge-graph entries, and related or suggested queries) is screened by both URL and content; matching records are withheld in full, and unrecognized provider fields are dropped.

    \item \textbf{Pre-truncation document inspection.}
    Full documents are inspected before truncation---checking both decoded source and extracted text for HTML, and extracted text for PDFs (withholding failed/empty extractions, unsupported formats, and oversized files). Only after passing inspection does the reader return up to 60{,}000 characters, never the raw download.

    \item \textbf{External auditing.}
    Per-task logs record search queries, filtering decisions, and fetched document hashes outside the agent's observation space so rejected content cannot leak via audit records.
\end{enumerate}

These controls reduce exposure to published evaluation material but do not establish that a run is free of leakage. An unlisted source may paraphrase a question or disclose its answer without using a recognizable benchmark marker. Conversely, an independent source may legitimately contain ten consecutive tokens from the question and be excluded. The protocol therefore trades some access to relevant evidence for a lower risk of direct answer retrieval.

\subsection{Agentic Evaluation Settings}

For benchmarks that do not provide a code framework, we conduct evaluations using Claude Code by default. Under this default setup, we set \texttt{max\_tokens} to 64k, the maximum context window to 512k tokens, and the context compaction threshold to 70\%. For all tasks requiring search tools, we uniformly configure the Serper search MCP tool.


\paratitle{Terminal-Bench 4.1 and DeepSWE.} We conduct evaluations using mini-swe-agent v2.4.6.

\paratitle{SWE-Atlas-QnA.} We conduct evaluations using mini-swe-agent v2.4.6 on SWE-Atlas-QnA-AA (the Artificial Analysis grading variant of SWE-Atlas-QnA). Responses are scored against 1,306 task-specific rubrics using GPT-6 Luna (xhigh reasoning effort) as the judge with 5-vote majority voting per criterion.

\paratitle{Toolathlon-verified.} We leave \texttt{max\_tokens} unset during evaluation.

\paratitle{Claw-Eval.} We evaluate and report results on 157 general tasks, excluding the four general tasks that require multimodal input.

\paratitle{YC-Bench.} When the conversation exceeds 10 turns, we retain only the 10 most recent turns.

\paratitle{EnterpriseOps-Gym.} We only report the strict pass rate for all models.

\paratitle{ALE-CLI v1.1.}
Our evaluation covers the \texttt{docker\_support} subset of 78 Linux tasks from the v1.1 release.
Our 78-task subset is a strict subset of the Linux split.
We only report strict pass rate (fraction of tasks with full score).


\paratitle{GDPval.}
We revise all original grading rubrics and remove disputed criteria. Then we report the mean rubric score across all 220 tasks.

\paratitle{OfficeQA-Pro v2.}
For each question, the agent has read-only access to the full corpus of 1,435 PDFs and must locate the relevant documents and pages without source hints.
  
\paratitle{APEX-Agents v1.1.}
We run the official \texttt{loop\_truncated\_tools\_agent}
on all 240 tasks with 100 steps per task. We only report the strict pass rate for all models.

\paratitle{BankerToolBench.}
The harness is OpenCode 1.18.32 with the official system prompt.

\paratitle{WorkspaceBench Lite.}
For the English Lite split of 100 tasks, we use data from revision \texttt{3491f9e} and the official judge prompts.

\paratitle{WorkBuddy-Bench.}
We evaluate WorkBuddy-Bench with CodeBuddy Code across all 260 tasks (80 code, 70 web, 60 security, and 50 office) inside their per-task official sandbox images using the pinned official composite verifier (commit \texttt{625b223}).
Each task is capped at 100 turns, and deliverables are graded in the live sandbox using GLM-5.3-Flash as the LLM/VLM judge (with CodeBuddy Code~2.103.4 as the agent judge for web tasks), reporting the mean native reward.

\paratitle{HarveyLAB.}
We report only the strict pass rate for all models, resulting in relatively low absolute scores across all models.

\paratitle{FinFIRST.}
All 123 tasks from the FinFIRST V1 release (74 Chinese and 49 English) are evaluated in a network-enabled sandbox via shell access without dedicated search tools, capped at 400 turns per task.
The agent's final response is scored against the official itemized weighted rubrics with the official Chinese and English judge prompts, reporting the mean weighted score (0--100; sessions without a final answer score zero).

\paratitle{SpreadsheetBench v2.}
The evaluation uses the original 321-task set. File recalculation runs through LibreOffice 24.2.7.2, and the upstream evaluator is pinned with official settings.

\paratitle{BrowseComp, BrowseComp-ZH, HLE w/ search.} We evaluate on the first 100 questions.

\paratitle{DeepResearchBench II.}
Following the official leaderboard, tasks 112 and 114 are excluded due to identified issues; the remaining 130 tasks are pinned.

\paratitle{ResearchRubrics.}
All 101 tasks are evaluated with the official open-source binary scoring code and judge prompts.

\paratitle{DRACO.}
All 100 deep-research tasks are pinned to commit \texttt{ce07674}.
Agents retrieve online evidence via Serper (up to 500 turns per task).
Reports are judged in batches of 10 criteria (weights withheld), with per-task score $100 \times \mathrm{clamp}(\sum_{\mathrm{MET}} w / \sum_{w>0} w,\, 0,\, 1)$ (missing reports score zero).

\paratitle{FrontierFinance.}
All 220 date-anchored financial research tasks (11{,}543 rubrics in total) are evaluated from the Samaya FrontierFinance dataset using Serper web search (up to 300 turns per task).
Grading follows the official judge prompts in batches of 10 rubrics using a single judge model, reporting the qualification rate (missing answers mark all rubrics as unqualified).

\section{Acknowledgments}

We thank Bin Chen, Junjie Shi, Yanxi Xie, Yanzipeng Gao, and Zikang Liu for their involvement and discussions in this project.

\end{document}